\documentclass[10pt,twocolumn,letterpaper]{article}

\usepackage[pagenumbers]{cvpr} 

\usepackage{multirow}
\usepackage{cuted}   
\usepackage{currfile}
\usepackage{caption} 

\definecolor{cvprblue}{rgb}{0.21,0.49,0.74}
\usepackage[pagebackref,breaklinks,colorlinks,allcolors=cvprblue]{hyperref}

\def\confName{CVPR}
\def\confYear{2027}

\title{ATRNet-SOS: A new dataset around the world in 1,800 pairs of high-resolution, large-size, near-synchronous, semantic-enriched optical-SAR images}

\author{%
Xiaodong Chen\enspace Weijie Li\enspace Yongxiang Liu\enspace
Li Liu\textsuperscript{*}\enspace Ziyi Gao\enspace Jiehua Zhang\\
Zhiyuan Zhang\enspace Bowen Peng\enspace Jie Zhou\enspace
Zhen Liu\enspace Tianpeng Liu\enspace Bingwei Hui\\[4pt]
\textsuperscript{*}Corresponding author
}
\begin{document}
\maketitle
\setlength{\stripsep}{2pt}
\begin{strip}
    \centering
    \includegraphics[
        width=\textwidth
    ]{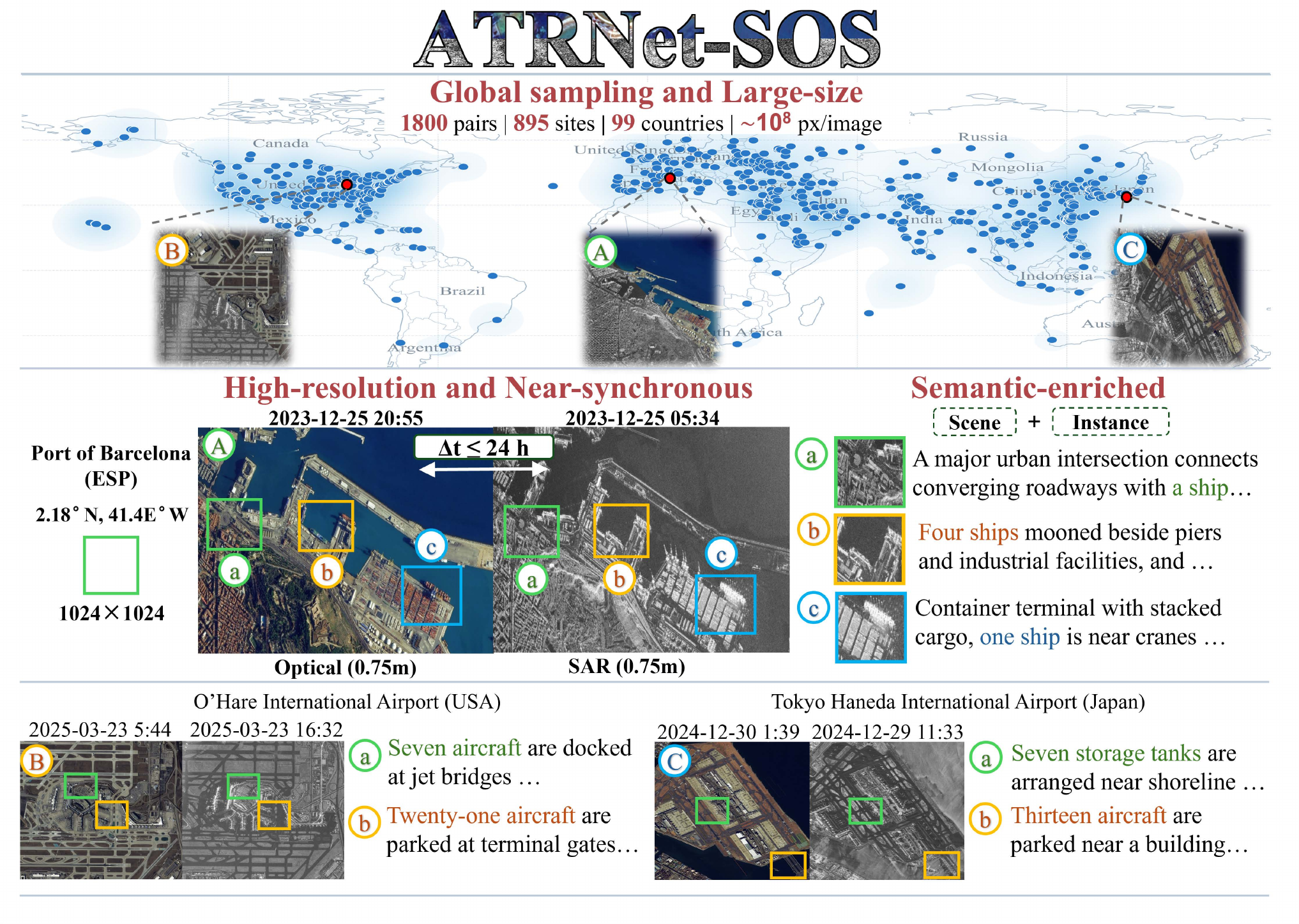}
    \captionsetup{hypcap=false}
    \captionof{figure}{
        \textbf{Characteristics of ATRNet-SOS.} (a) Global distribution of 895 sampling sites across 99 countries, covering diverse scenes and visual concepts. (b) A temporally proximate optical–SAR pair (\(\Delta t \leq 24\) h) with instance correspondences and grounded descriptions. (c) ATRNet-SOS combines a short temporal gap with instance-level supervision for dynamic targets. (d) It further integrates optical assistance, explicit annotation anchors, and sub-meter resolution—capabilities rarely available together in existing SAR–text datasets.
    }
    \label{fig:overview}
    \captionsetup{hypcap=true}
\end{strip}
\begin{abstract}
We introduce ATRNet-SOS, a large-scale dataset that addresses the inherent spatio-temporal misalignment and semantic fragmentation in existing multimodal SAR resources. It comprises 1,800 globally distributed, large-size optical–SAR image pairs with sub-meter resolution and near-synchronous acquisition within 24 hours, effectively mitigating cross-modal discrepancies induced by temporal changes. To bridge the semantic gap, we curate over 122K registered patch pairs and provide multilevel captions that simultaneously support scene-level understanding and instance-level reasoning. These properties establish ATRNet-SOS as a comprehensive resource for SAR–language learning. Building upon it, we propose ATRCLIP, which utilizes optical privileged supervision to enhance SAR visual representation and vision–language understanding. Extensive experiments on visual representation learning and downstream tasks consistently demonstrate the value of both ATRNet-SOS and ATRCLIP, providing a solid foundation for future multimodal SAR research.

\end{abstract}    
\section{Introduction}
\label{sec:intro}


Multimodal learning is a promising paradigm for SAR image interpretation~\cite{radford2021learning,liu2024remoteclip, he2025sar,wei2026sarlang,wang2025sarclip,tacmt}. SAR imagery is difficult to interpret due to speckle noise, geometric distortions, and limited semantic cues in scattering patterns~\cite{multiview,GENG2026704,SARASEF--OVSeg,sarjepa,saratr,saratr2,ATRNet-STAR}. Paired optical images and text annotations can enrich SAR representations with semantic information beyond scattering alone and support tasks such as cross-modal registration, object detection, visual grounding, and scene understanding~\cite{liu2026sarmae,CROMA,Ultra-high-resolution,MHFNet,CROSS-MODAL-ADAPTION}. High-quality multimodal data are therefore essential for advancing SAR interpretation from scene-level alignment to fine-grained semantic understanding~\cite{umgclip,maskgrounding,fgclip,refiningclip}.

Despite recent progress, existing multimodal SAR datasets remain fundamentally limited by inconsistencies in both physical observations and semantic supervision.

First, at the physical level, reliable cross-modal learning is undermined by spatio-temporal misalignments. Temporally, datasets like OGSOD~\cite{ogsod} and SpaceNet6~\cite{spacenet6} permit acquisition intervals ranging from 7 days to a month. Such gaps introduce severe scene changes, making dynamic targets (e.g., ships, aircraft) difficult to associate and thereby corrupting optical-derived captions~\cite{cross-modal-ship,MHFNet,fusionship}. Spatially, many datasets aggregate heterogeneous sources with drastic resolution shifts (e.g., SARLANG spans 0.1–25~m)~\cite{wang2025sarclip,STCC,wei2026sarlang,ma2025sarvlm}, presenting inconsistent visual evidence that hinders the learning of fine-grained structural correspondences.

Second, at the semantic level, most existing resources suffer from context truncation and fragmented supervision. Spatial coverage is often restricted (e.g., SpaceNet6~\cite{spacenet6} covers merely 120 km², and SEN12MS~\cite{sen12ms} tiles scenes into 256×256 patches), preventing models from capturing long-range dependencies. Furthermore, language annotations are inherently one-sided: annotation-driven captions focus solely on predefined targets while omitting the scene context~\cite{ma2025sarvlm,wei2026sarlang,wang2025sarclip,he2025sar,sarchat-2m}, whereas optical-derived captions capture the global content but often lack explicit instance-level details~\cite{2026sarlo80,STCC}.

Consequently, existing resources rarely combine temporally reliable physical pairing with comprehensive, multi-level (scene- and instance-level) language annotations.


\begin{figure}[!t]
\centering
\includegraphics[width=0.48\textwidth]{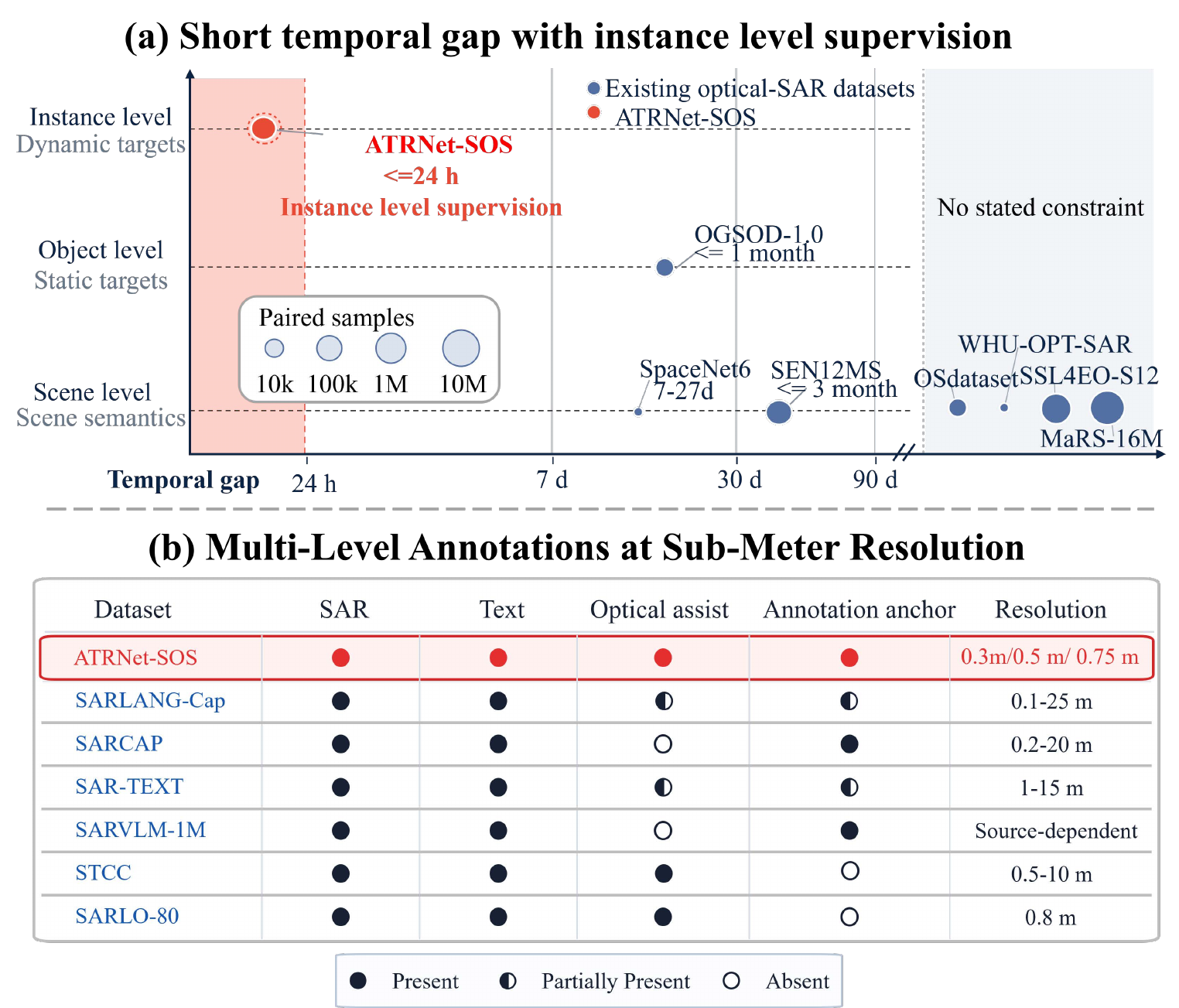}
\caption{ATRNet-SOS addresses key gaps in existing datasets by (a) providing sub-meter optical–SAR pairs acquired within 24 hours, (b) with instance-level annotations and grounded descriptions for dynamic targets.}
\label{fig:fewshot_top1}
\end{figure}

Motivated by these limitations, we introduce ATRNet-SOS, a large-scale multimodal dataset designed to advance SAR understanding. As illustrated in Fig.~\ref{fig:overview}, ATRNet-SOS contains 1,800 optical–SAR image pairs collected from 895 sites across 99 countries, with each sample averaging approximately $10^{8}$ pixels. Meanwhile, it provides images at 0.3 m, 0.5 m, and 0.75 m resolutions, offering both fine-grained details and broad scene context for models to learn fine-grained structures and long-range contextual information. Notably, each optical–SAR pair is acquired within a temporal gap of no more than 24 hours, significantly shorter than those in existing datasets. Near-synchronous acquisition mitigates cross-modal semantic discrepancies caused by temporal scene changes, enabling reliable cross-modal alignment and multimodal representation learning for dynamic targets (Fig.~\ref{fig:fewshot_top1}(a)).

\begin{figure}[!t]
\centering
\includegraphics[width=0.45\textwidth]{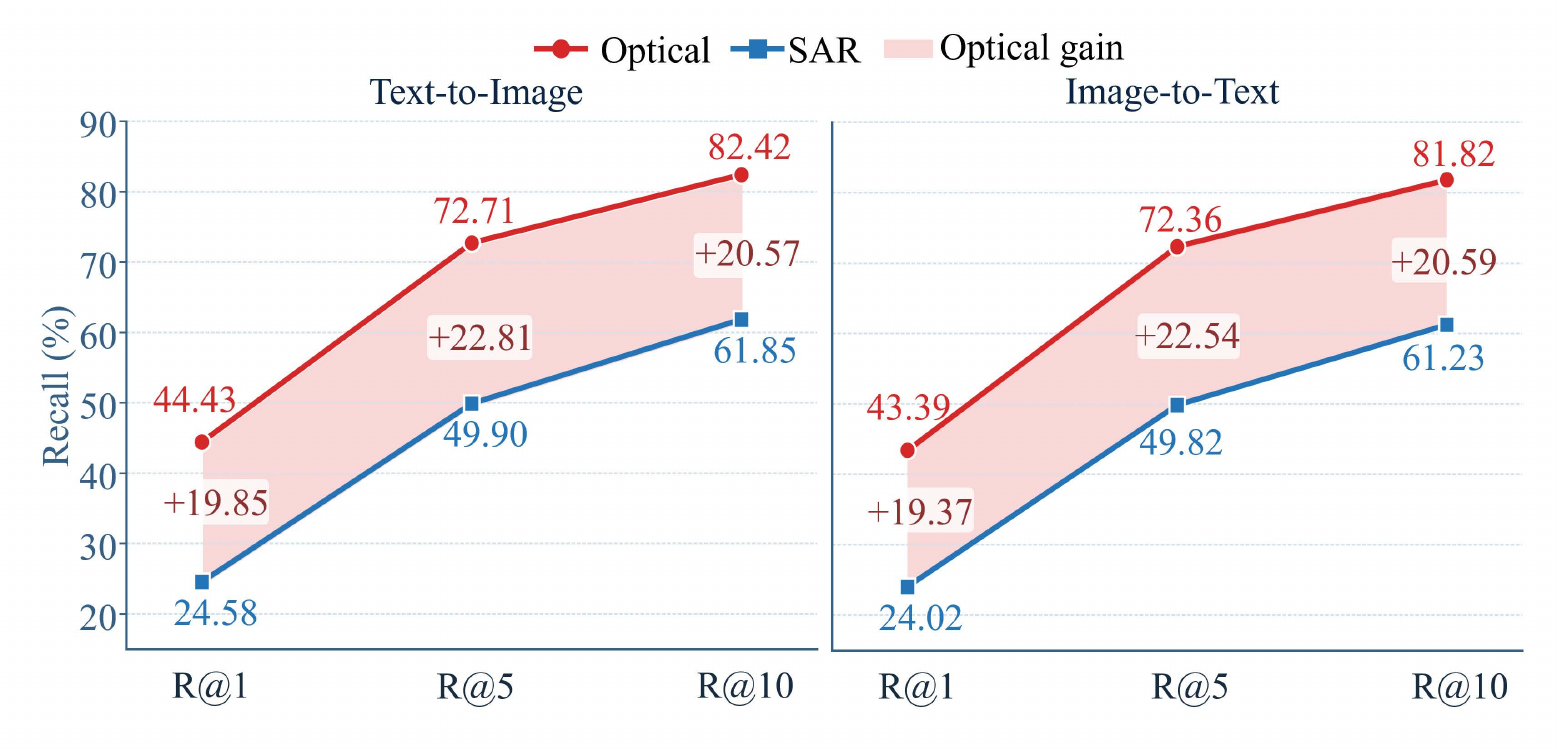}
\caption{\textbf{Comparison of text–image retrieval performance.} Using paired optical–SAR images with identical captions, optical features consistently outperform SAR at R@1/5/10 in both retrieval directions, indicating that optical features respond more effectively to textual annotations. }
\label{fig:compairison}
\end{figure}
Moreover, we curate a semantically enriched subset of more than 122K registered optical–SAR patch pairs from ATRNet-SOS. Cross-modal object correspondences are explicitly verified using oriented bounding-box annotations, ensuring that matched targets refer to the verified cross-modal instance correspondence. Objects affected by temporal changes are separately identified to prevent spurious cross-modal associations. Using optical imagery as auxiliary contextual evidence and SAR-side instance annotations as factual grounding, we construct SAR-oriented multi-level captions for each patch, covering scene context, target categories and counts, and spatial organization. This design provides semantically rich SAR supervision that integrates scene-level context, instance-level grounding, and reliable physical correspondence (Fig.~\ref{fig:fewshot_top1}(b)).

 Motivated by the observation that optical features exhibit stronger semantic responsiveness to textual annotations (Fig.~\ref{fig:compairison}), we design ATRCLIP, which uses paired optical imagery as privileged supervision during training enhance SAR representation learning. ATRCLIP comprises two complementary components. Multi-Granularity Optical Assistance (MGOA) provides optical guidance at both scene and instance levels to enhance SAR visual representations, whereas Multi-Level Transitive Path Consistency (TPC) employs optical representations as a semantic bridge to regularize direct SAR--text alignment. ATRCLIP transfers complementary structural and semantic relations to the SAR encoder. Extensive experiments on visual representation learning and cross-modal retrieval consistently validate the effectiveness of both ATRNet-SOS and ATRCLIP. 

Our contributions are as follows: 
\begin{itemize}
    \item We construct ATRNet-SOS, a large-scale, globally distributed, near-synchronous optical–SAR dataset with sub-meter resolutions; 
    \item We provide subset of 122K registered patch pairs with semantic enriched multi-level captions; 
    \item We develop ATRCLIP as a strong baseline and demonstrate its effectiveness on visual representation learning and cross-modal semantic alignment.
\end{itemize}

\section{Related Work}

\subsection{SAR Vision{-}Language Learning}
CLIP~\cite{radford2021learning} establishes a general paradigm for cross modal transfer by aligning visual representations with natural language through large scale contrastive learning. RemoteCLIP~\cite{liu2024remoteclip} and RS5M~\cite{RS5M} extend this paradigm to remote sensing by integrating heterogeneous annotations into vision language supervision. Recent studies have increasingly focused on SAR imagery. SARCLIP (Wang et al.)~\cite{wang2025sarclip} introduces a detection to caption strategy that converts object detection annotations into language descriptions, while SARVLM~\cite{ma2025sarvlm} introduces progressive domain transfer to improve semantic understanding and target recognition. SARLANG-1M~\cite{wei2026sarlang} expands SAR language supervision through fine grained descriptions and multitask annotations. More recently, FUSAR-KLIP~\cite{yang2025fusar} incorporates geographical knowledge and hierarchical semantics to enrich scene descriptions and spatial relationships. Together, these works demonstrate the growing effectiveness for SAR vision language learning.

However, descriptions derived from annotations provide relatively object information, while their semantic content remains constrained by the original labels and often offers limited characterization of complex scene context~\cite{ChatEarthNet,task-driven,VRSBench}. Optical assisted captioning provides richer scene semantics, as explored by SARLO- 80~\cite{2026sarlo80} and STCC~\cite{STCC}, but target descriptions are typically embedded within holistic captions rather than explicitly grounded to corresponding SAR instances~\cite{describe-earth,Entity-Guided,maskgrounding,refiningclip}. Moreover, temporal gaps between acquisitions can induce scene- and target-level changes, substantially reducing the effectiveness of optical assistance~\cite{TOWARD-ROBUST,aircraft-change,anytimeformer}. Therefore, how to construct SAR textual supervision that is both semantically comprehensive and reliably grounded remains an open problem.

\subsection{Optical{-}SAR Multimodal Learning}
Optical and SAR imagery provide complementary observations and have been widely studied for multimodal representation learning in recent years~\cite{CIRSM-Net,Ultra-high-resolution,SoftFormer,GLCD-DA,skysense,ogsod}.  CROMA~\cite{CROMA} combines radar–optical contrastive learning with masked reconstruction on spatially and temporally aligned Sentinel-1 and Sentinel-2 data to learn unimodal and multimodal representations. MMEarth~\cite{mmearth} learns geospatial representations through multimodal pretext tasks, while SkySense~\cite{skysense,skysense-o} and AnySat~\cite{anysat} learn transferable representations across sensors, resolutions, and spatial scales. OmniRSCLIP~\cite{OmniRSCLIP} further extends the alignment of vision language to heterogeneous remote sensing modalities, including SAR.

Existing methods generally use optical imagery either for general cross-sensor representation learning or as an intermediate domain for transfer to SAR. In contrast, we use paired optical observations as sample-specific privileged supervision for SAR vision--language learning. Their structural and semantic cues reduce reliance on local SAR intensity variations and encourage more stable object and scene representations~\cite{liu2026sarmae,Extracting_Building,CROSS-MODAL-ADAPTION}. Verified instance correspondence further extends this supervision from global scenes to individual targets.

\begin{figure}[!t]
\centering
\includegraphics[width=0.5\textwidth]{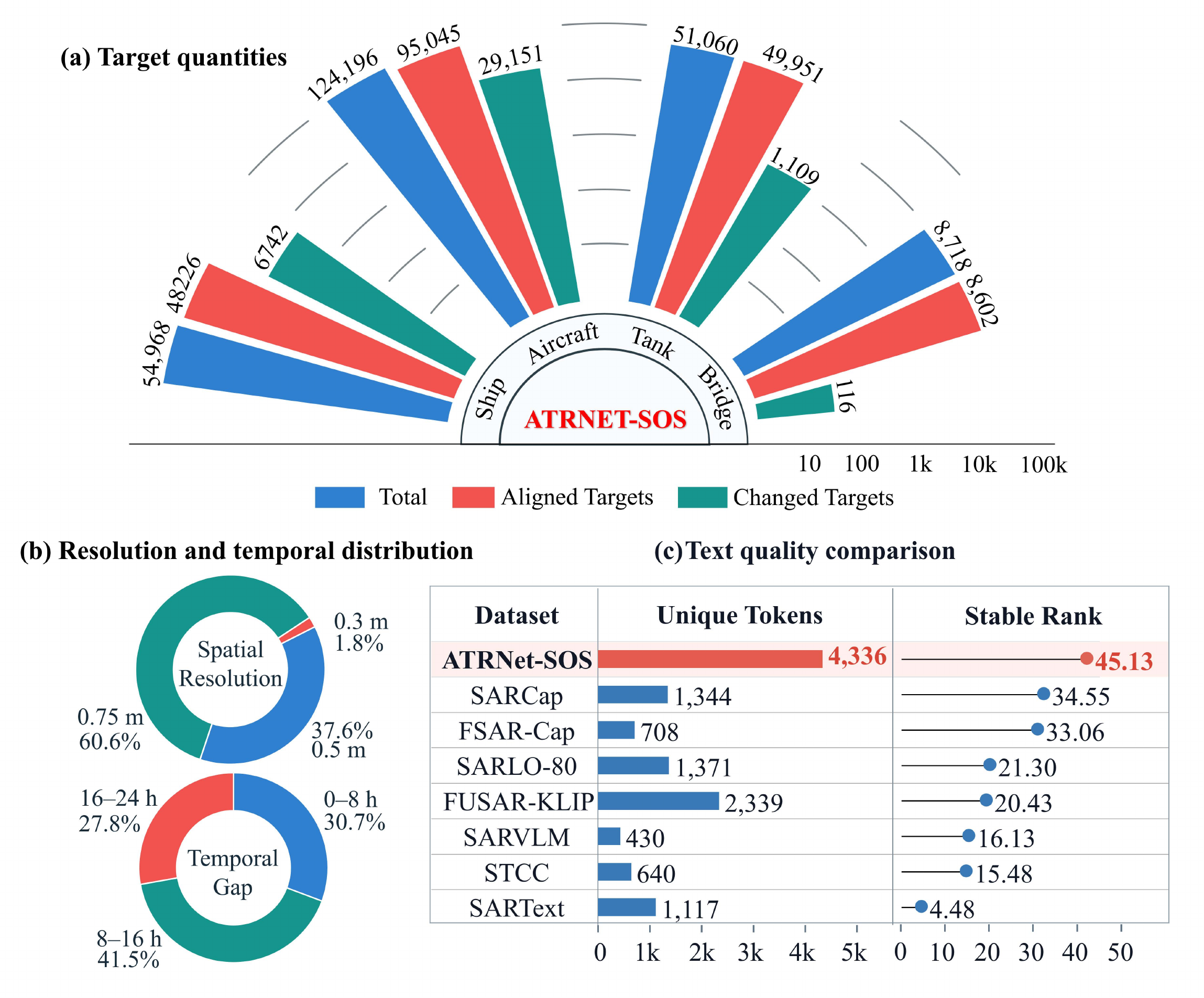}
\caption{ \textbf{Statistics and text-quality analysis of ATRNet-SOS.} (a) Target quantities across four categories. (b) Spatial-resolution and temporal-gap distributions. (c) ATRNet-SOS achieves the highest unique-token count and stable rank among representative SAR–text datasets, indicating richer vocabulary and reduced low-rank redundancy. }
\label{fig:统计图}
\end{figure}
\section{ATRNet-SOS dataset}
We introduce ATRNet-SOS, a globally distributed dataset of large-size, high-resolution, and near-synchronous optical--SAR observations for multimodal SAR interpretation. It comprises 1,800 full-scene optical--SAR pairs with spatial registration and near-synchronous acquisition. Within each pair, optical imagery provides dense appearance, structural, and contextual cues, guiding SAR features to better capture textual semantics (Fig.~\ref{fig:compairison}). SAR-oriented descriptions encode scene content, target attributes, and spatial relationships. Together, they couple fine-grained visual evidence with explicit semantic supervision, supporting comprehensive and interpretable SAR interpretation.
\subsection{Global Large-Extent Optical--SAR Collection}
Data collection was organized as a global, multi-year survey. From January 2023 to June 2026, we sampled 895 sites across 99 countries and obtained 1,800 full-scene optical--SAR pairs, with approximately $10^8$ pixels per image on average. This geographically distributed acquisition encompasses diverse climatic conditions, terrain types, and scene configurations, broadening the data distribution and supporting cross-regional generalization. Moreover, the large spatial extent allows each registered pair to be flexibly cropped into paired patches of different sizes and contextual ranges, facilitating adaptation to the specific input and spatial-context requirements of diverse downstream tasks. The dataset covers three sub-meter resolution levels: 0.75~m accounts for 60.6\% of the imagery, 0.5~m for 37.6\%, and 0.3~m for the remaining 1.8\% (Fig.~\ref{fig:统计图}(b)). This controlled resolution range provides a consistent basis for cross-modal registration, patch generation, and semantic annotation.

\subsection{Temporally Constrained Aligned Acquisition}
Reliable optical--SAR pairing requires not only spatial registration but also temporal consistency. Therefore, ATRNet-SOS constrains the acquisition gap of every optical--SAR pair to no more than 24 hours. This near-synchronous setting reduces temporal scene variations and increases the likelihood that the same dynamic targets remain observable across both modalities, making instance-level correspondence verification feasible. In comparison, the longer acquisition intervals of representative datasets~\cite{ogsod,spacenet6,sen12ms} increase cross-modal scene changes and make dynamic-target correspondence unreliable. Their supervision is therefore primarily limited to scene-level alignment or static structures such as storage tanks and bridges. By strictly constraining the acquisition interval, ATRNet-SOS extends verified optical--SAR correspondence beyond scenes and stationary objects to dynamic targets such as aircraft and ships.

Building on the near-synchronous setting, we annotate four target categories---aircraft, ships, storage tanks, and bridges (Fig.~\ref{fig:统计图}(a))---across the entire full-scene collection using DOTA-format~\cite{DOTA,dota2} oriented bounding-box. Each SAR instance is labeled as aligned only when its physical correspondence can be confirmed in the paired optical observation. A subset of targets without correspondence is separately labeled as changed targets. 


Furthermore, we select approximately one third of them to construct a standardized patch-level subset. After spatial registration, each selected scene pair is partitioned into $1024\times1024$ patches with annotations.  Following annotation mapping and quality filtering, this process yields more than 122K registered optical--SAR patch pairs with multilevel captions in Sec.~\ref{sec:instance}.

\subsection{Instance Grounded Multi-level SAR Captions}
\label{sec:instance}
Although the optical--SAR patches are spatially registered, optical information needs to be anchored to verified target instances before it can be used to refine SAR descriptions. We therefore use the oriented bounding-box annotations as instance-level anchors for SAR caption correction. 

Leveraging the verified instance correspondences, we construct semantic enriched, multi-level textual annotations by integrating complementary evidence from both modalities. Optical imagery provides auxiliary cues about scene layout, background context, and object--environment relationships, while SAR-side oriented bounding-box anchor factual information about target categories, counts, and spatial distributions. For each SAR patch, we generate five diverse descriptions with varied linguistic expressions, covering scene context, target composition, quantitative relationships, and spatial organization. Targets observed only in the optical image because of temporal changes are excluded, ensuring that every description remains grounded in the corresponding SAR content. Unlike existing SAR caption datasets that rely primarily on scene-level descriptions or structured object labels, our annotation scheme integrates contextual, compositional, quantitative, and spatial information, yielding more diverse and semantically comprehensive SAR descriptions.

To demonstrate the greater lexical richness and semantic diversity enabled by our annotation strategy, we compare ATRNet-SOS with publicly available SAR vision--language datasets. For each dataset, we randomly sample 3,000 captions, encode them into a feature matrix, and measure both the number of unique tokens and the stable rank, which characterize lexical coverage and effective semantic dimensionality. We repeat the analysis over 10 random draws and report the mean results in Fig.~\ref{fig:统计图}(c). ATRNet-SOS achieves 4,336 unique tokens and a stable rank of 45.13, attaining the highest values among all compared datasets. The larger unique-token count indicates broader lexical coverage, while the higher stable rank reflects greater effective dimensionality in the text-feature space.

\begin{figure*}[!t]
\centering
\includegraphics[width=0.8\textwidth]{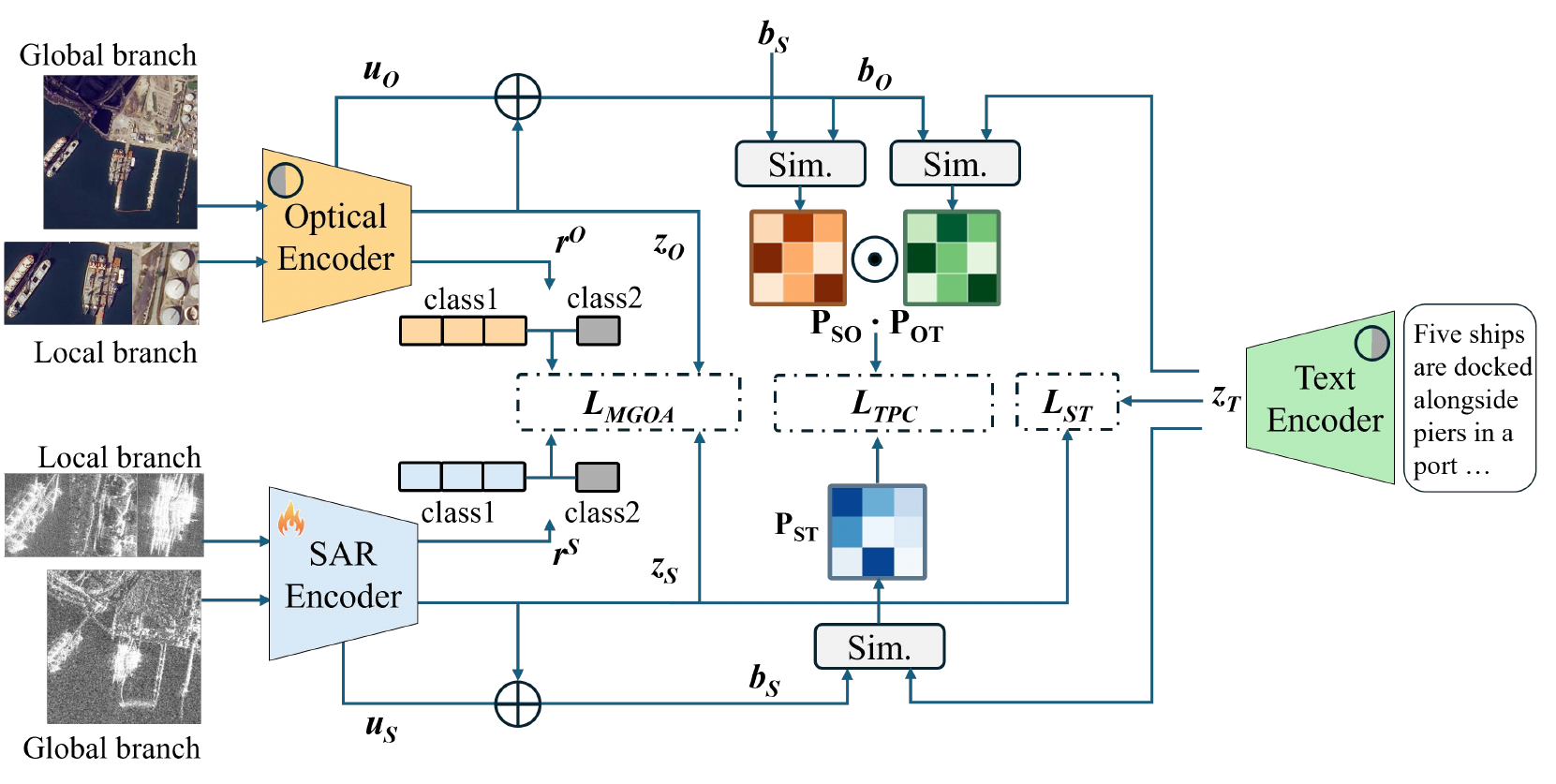}
\caption{ \textbf{Framework of ATRCLIP.} MGOA transfers optical supervision from scene-level correspondence to instance-level alignment and relational structure, while TPC propagates optical guidance into the SAR–Text semantic space through an optical-mediated transitive path. }
\label{fig:总框架图}
\end{figure*}

\section{Proposed ATRCLIP}
\subsection{Overall Framework}
ATRNet-SOS provides near-synchronous optical--SAR pairs with multilevel captions, enabling optical imagery to serve as sample-specific auxiliary supervision for multimodal SAR learning. Accordingly, we propose ATRCLIP, comprising MGOA and TPC, as illustrated in Fig.~\ref{fig:总框架图}. MGOA injects scene and instance level optical guidance into SAR representations, while TPC uses optical features as an intermediate bridge to regularize SAR--text alignment. Together, they encourage the SAR encoder to capture stable object structures and scene semantics during training.




\subsection{Multi Granularity Optical Assistance}
\subsubsection{Scene Level Optical Guidance}
We first establish global correspondence between paired SAR and optical observations. For valid pairs, let $Z_S$ and $Z_O$ denote the normalized global representations within a batch. The optical-SAR similarity matrix is defined as $Q_{\mathrm{SO}}=s_{\mathrm{SO}}Z_SZ_O^{\top}$, where $s_{\mathrm{SO}}$ is a learnable similarity scale. We use a symmetric contrastive objective:
\begin{equation}
\frac{1}{2}
\left[
\mathrm{CE}(Q_{\mathrm{SO}},y)
+
\mathrm{CE}(Q_{\mathrm{SO}}^{\top},y)
\right],
\label{eq1}
\end{equation}
where $\mathrm{CE}(\cdot,\cdot)$ denotes the cross entropy loss, and $y_i=i$ specifies the paired correspondence within the batch. This objective transfers global scene structure and contextual information from optical observations to the SAR encoder.
\subsubsection{Instance Level Optical Guidance}
Scene level alignment does not explicitly distinguish individual targets within complex scenes. We therefore leverage verified instance correspondences established from paired OBB annotations in the paired images to construct matched target crops. For each verified correspondence, we extract matched target crops with additional surrounding context. The crops are resized and processed by the same visual encoders used for full images, introducing instance-level supervision without an additional object encoder.

Let $r_i^S$ and $r_i^O$ denote normalized SAR and optical representations of the $i$th instance, respectively. We define the cross modal instance similarity as
$A_{ij}=(r_i^S)^\top r_j^O/\tau_I$.
The instance correspondence objective is

\begin{equation}
\mathcal{L}_{I}
=
\frac{1}{2}
\left[
CE(A,y)
+
CE(A^\top,y)
\right],\quad y_i=i
\label{eq:instance_alignment}
\end{equation}
where $y_i=i$ identifies the unique optical counterpart of the $i$-th SAR instance.

To capture the structural relationships among corresponding targets, we introduce Instance Relation Distillation (IRD). For each modality $m\in\{S,O\}$, we compute
$G_{ij}^m=(r_i^m)^\top r_j^m/\tau_R$ for $i\neq j$, mask the diagonal,
and obtain the relation distribution
$P_i^m=\operatorname{Softmax}(G_i^m)$. Using the optical distribution
as a detached teacher, we define



\begin{equation}
\mathcal{L}_{\mathrm{IRD}}
=
\frac{1}{N_I}
\sum_{i=1}^{N_I}
D_{\mathrm{KL}}
\left(
\operatorname{sg}(P_i^O)
\Vert
P_i^S
\right).
\label{eq:ird}
\end{equation}

where $N_I$ is the number of instances and $\operatorname{sg}(\cdot)$ denotes stop-gradient. The overall MGOA objective is
\begin{equation}
\mathcal{L}_{MGOA}=
\mathcal{L}_{\mathrm{SO}}
+
\beta_I\mathcal{L}_{I}
+
\beta_R\mathcal{L}_{\mathrm{IRD}}.
\label{eq}
\end{equation}


\subsection{Multi-Level Transitive Path Consistency}
\label{sec:tpc}

MGOA transfers optical knowledge mainly within the visual feature space. Optical--SAR alignment primarily strengthens correspondence within the visual feature space, leaving its contribution to SAR--text alignment indirect. We therefore introduce TPC, which uses optical representations to construct an intermediate transitive path between SAR observations and text, thereby propagating optical guidance into the SAR--text semantic space.

\subsubsection{Multi Level Visual Bridge}
To complement the global semantics of final CLIP embeddings with local structure, we project intermediate patch tokens from multiple Transformer layers into a shared space and fuse them with learnable layer weights for each modality $m\in\{S,O\}$:
\begin{equation}
\mathbf{u}_m =
\mathbf{W}_B
\operatorname{Norm}\!\left(
\sum_{l \in \mathcal{L}}
a_l\!\left(\mathbf{H}_m^{(l)}\right)
\right).
\label{eq:shared_projection}
\end{equation}
where \(\mathbf{W}_B\) denotes the projection matrix shared across modalities. We then construct an enhanced representation using a bounded residual connection:
\begin{equation}
b_m=
\operatorname{norm}
\left(
z_m+\gamma u_m
\right),
\quad
m\in{\{S,O\}}.
\label{eq3}
\end{equation}
Here, $b_m$ denotes the enhanced global representation and $\gamma$ limits the contribution of intermediate features, allowing local structural information to serve as a complement.

\subsubsection{Optical Mediated Semantic Path}
Using the enhanced SAR and optical representations, we construct an indirect SAR-to-text path using the optical modality as a bridge feature:

\begin{equation}
\begin{array}{@{}l@{\;}c@{\;}l@{}}
P_{\mathrm{SO}}
& = &
\operatorname{Softmax}
\left(b_Sb_O^\top/\tau_{\mathrm{SO}}\right),
\\
P_{\mathrm{OT}}
& = &
\operatorname{Softmax}
\left(b_Oz_T^\top/\tau_{\mathrm{OT}}\right),
\\
P_{\mathrm{bridge}}
& = &
P_{\mathrm{SO}}P_{\mathrm{OT}}.
\end{array}
\label{eq:optical_bridge}
\end{equation}

Here, $P_{\mathrm{bridge}}$ marginalizes over optical candidates, transferring optical--language associations to SAR observations. We regularize the direct SAR--text distribution using this optical-mediated path:

\begin{equation}
P_{\mathrm{ST}}
=\operatorname{Softmax}
\left(b_S\operatorname{sg}(z_T)^\top/\tau_{\mathrm{ST}}\right),\
\label{eq:tpc}
\end{equation}
Here, $b_S$ and $z_T$ denote the enhanced SAR representation
and normalized text embeddings. We use the Jensen--Shannon divergence
$D_{\mathrm{JS}}$ to minimize the distributional discrepancy between the direct distribution
$P_{\mathrm{ST}}$ and the detached optical-mediated distribution
$P_{\mathrm{bridge}}$. 
\begin{equation}
\mathcal{L}_{\mathrm{TPC}}
=D_{\mathrm{JS}}\left(
P_{\mathrm{ST}}
\Vert \operatorname{sg}(P_{\mathrm{bridge}})
\right).
\end{equation}
TPC transfers optical--language associations to SAR by enforcing
consistency between the direct and optical-mediated semantic paths.
The optical branch is used only during training and discarded at
inference, leaving only the SAR and text encoders.
\subsection{Training Objective and Inference}
\label{sec:objective}

Each SAR image in ATRNet-SOS is paired with multiple valid
descriptions. We therefore optimize direct SAR--text alignment using
the symmetric multi-positive objective
\begin{equation}
\mathcal{L}_{\mathrm{ST}}
=
\frac{1}{2}\left[
\mathcal{L}_{\mathrm{MP}}
(S_{\mathrm{ST}},M_{\mathrm{ST}})
+
\mathcal{L}_{\mathrm{MP}}
(S_{\mathrm{ST}}^\top,M_{\mathrm{ST}}^\top)
\right],
\label{eq:st_objective}
\end{equation}
where $S_{\mathrm{ST}}=z_Sz_T^\top/\tau_{\mathrm{ST}}$, and
$M_{\mathrm{ST}}$ marks captions associated with the same SAR image.
The complete training objective is
\begin{equation}
\mathcal{L}
=
\mathcal{L}_{\mathrm{ST}}
+
\lambda_M\mathcal{L}_{\mathrm{MGOA}}
+
\lambda_T\mathcal{L}_{\mathrm{TPC}},
\label{eq:full_objective}
\end{equation}
The $\lambda_M$ and $\lambda_T$ balance the two optical-guided
objectives. Here, $\mathcal{L}_{\mathrm{ST}}$ establishes direct
SAR--text alignment, while MGOA and TPC transfer optical supervision
through the visual and semantic spaces, respectively. The optical branches are used only during training, and inference retains only the SAR and text encoders.

\section{Experiments}
\label{sec:experiments}
\subsection{Training Settings}


ATRCLIP follows a two-stage training scheme: the optical and text encoders are first pretrained on ATRNet-SOS optical--text pairs, then jointly optimized with a SAR encoder initialized from OpenCLIP~\cite{openclip}. We evaluate ATRNet-SOS and ATRCLIP across three settings: object-level localization and representation learning (detection and fine-grained classification), scene-level representation learning (scene classification), and cross-dataset image--text retrieval. All methods use consistent protocols within each task, with additional experiments and implementation details provided in the supplementary material.


\subsection{Object-Level Localization and Representation Learning}
\label{sec:object_level}

We evaluate object-level representations through detection on SSDD~\cite{SSDD} and frozen-backbone fine-grained classification on
FUSAR-Ship~\cite{fusarship}. As shown in Table~\ref{tab:target_level_results}, CLIP pretrained on ATRNet-SOS outperforms existing SAR and remote-sensing CLIP models on most metrics, demonstrating the value of ATRNet-SOS for transferable object-level SAR representation learning.

Under the same ATRNet-SOS training data and ViT-B/16
backbone, ATRCLIP further improves SSDD mAP to 50.30 and ${AP_{75}}$ to 55.92, corresponding to gains of 1.61 and 4.40 points over the CLIP baseline. This suggests that the improvements extend beyond coarse object localization to more precise bounding-box predictions. Meanwhile, the performance gains on FUSAR-Ship persist with a frozen backbone, indicating that the benefits are reflected in the pretrained representations rather than relying solely on downstream fine-tuning. 

\begin{table}[t]
\centering
\caption{Target-level localization and feature learning results on SSDD and FUSAR-Ship.
\textbf{Best} and \underline{second-best} results are highlighted.}
\label{tab:target_level_results}
\resizebox{\columnwidth}{!}{
\begin{tabular}{l c ccc cc}
\toprule
& & \multicolumn{3}{c}{SSDD} 
& \multicolumn{2}{c}{FUSAR-Ship} \\
\cmidrule(lr){3-5}
\cmidrule(lr){6-7}
Method & Backbone 
& mAP$\uparrow$ 
& AP$_{50}\uparrow$ 
& AP$_{75}\uparrow$
& Top-1$\uparrow$ 
& Top-3$\uparrow$ \\
\midrule
OpenCLIP~\cite{openclip}       
& ViT-B/16 & 46.61 & 84.54 & 47.21 & 59.25 & 77.93 \\
RemoteCLIP~\cite{liu2024remoteclip}     
& ViT-B/32 & 36.56 & 71.84 & 33.11 & 60.34 & 73.81 \\
SARCLIP~\cite{SARCLIP2025}        
& ViT-B/16 & 47.45 & \underline{84.72} & 50.01 & 77.28 & 93.33 \\
 GeoRSCLIP~\cite{RS5M}           
& ViT-B/32 & 35.53 & 71.05 & 31.92 & 53.40 & 69.12 \\
SARVLM~\cite{ma2025sarvlm}         
& ViT-B/32 & 38.87 & 75.14 & 35.61 & 77.21 & 92.55 \\
\midrule
\multicolumn{7}{l}{\textit{Pretrained on ATRNet-SOS}} \\
CLIP (base)      
& ViT-B/16 
& \underline{48.69}
& 84.54
& \underline{51.52}
& \underline{82.65}
& \underline{95.24} \\
\textbf{ATRCLIP (ours)} 
& ViT-B/16
& \textbf{50.30}
& \textbf{86.35}
& \textbf{55.92}
& \textbf{83.98}
& \textbf{96.67} \\
\bottomrule
\end{tabular}}
\end{table}

\begin{table}[t]
\centering
\caption{Scene classification results on PIE-RGB-SAR with frozen backbones and 6-epoch downstream training.}
\label{tab:pie_scene_classification}
\footnotesize
\setlength{\tabcolsep}{5pt}
\renewcommand{\arraystretch}{1.05}
\begin{tabular}{l c cccc}
\toprule
Method & Backbone
& P$\uparrow$ & R$\uparrow$ & F1$\uparrow$ & mAP$\uparrow$ \\
\midrule
OpenCLIP~\cite{openclip}
& ViT-B/16
& 70.33 & 66.12 & 68.16 & 78.12 \\

RemoteCLIP~\cite{liu2024remoteclip}
& ViT-B/32
& 69.21 & 66.02 & 67.58 & 77.83 \\

SARCLIP~\cite{SARCLIP2025}
& ViT-B/16
& 78.14 & 67.86 & 72.64 & 84.61 \\

 GeoRSCLIP~\cite{RS5M}
& ViT-B/32
& 68.78 & 65.92 & 67.32 & 75.39 \\

SARVLM~\cite{ma2025sarvlm}
& ViT-B/32
& 77.20 & 68.19 & 72.42 & 82.39 \\

\midrule
\multicolumn{6}{l}{\textit{Pretrained on ATRNet-SOS}} \\
CLIP (base)
& ViT-B/16
& \underline{81.28}
& \underline{70.09}
& \underline{75.27}
& \underline{88.13} \\

\textbf{ATRCLIP (ours)}
& ViT-B/16
& \textbf{83.39}
& \textbf{71.04}
& \textbf{76.72}
& \textbf{88.95} \\

\bottomrule
\end{tabular}
\vspace{-2mm}
\end{table}








\begin{table}[t]
\centering
\caption{Cross-dataset SAR--text retrieval results on STCC.
We report Recall@1, Recall@5, and Recall@10 for both text-to-image (T$\rightarrow$I)
and image-to-text (I$\rightarrow$T) retrieval.}
\label{tab:retrieval_results_stcc}
\footnotesize
\setlength{\tabcolsep}{5pt}
\renewcommand{\arraystretch}{1.05}
\begin{tabular}{l ccc ccc}
\toprule
& \multicolumn{6}{c}{STCC} \\
\cmidrule(lr){2-7}

& \multicolumn{3}{c}{T$\rightarrow$I}
& \multicolumn{3}{c}{I$\rightarrow$T} \\
\cmidrule(lr){2-4}
\cmidrule(lr){5-7}

Method
& R@1 & R@5 & R@10
& R@1 & R@5 & R@10 \\
\midrule
OpenCLIP~\cite{openclip}
& 0.01 & 0.04 & 0.08
& 0.01 & 0.05 & 0.18 \\

RemoteCLIP~\cite{liu2024remoteclip}
& 0.03 & 0.21 & 0.44
& 0.02 & 0.18 & 0.37 \\

 GeoRSCLIP~\cite{RS5M}
& 0.10 & 0.65 & 1.32
& 0.08 & 0.34 & 0.68 \\

SARCLIP~\cite{SARCLIP2025}
& 0.10 & 0.58 & 1.06
& 0.14 & 0.48 & 0.96 \\

SARVLM~\cite{ma2025sarvlm}
& 0.48 & 1.64 & 3.42
& 0.72 & 2.02 & 4.04 \\

\midrule
\multicolumn{7}{l}{\textit{Pretrained on ATRNet-SOS}} \\

CLIP (base)
& \underline{0.77}
& \underline{3.75}
& \underline{6.11}
& \underline{1.01}
& \underline{4.38}
& \underline{7.65} \\

\textbf{ATRCLIP (ours)}
& \textbf{1.44}
& \textbf{5.58}
& \textbf{10.53}
& \textbf{2.55}
& \textbf{8.77}
& \textbf{13.40} \\

\bottomrule
\end{tabular}
\end{table}

\begin{table}[t]
\centering
\caption{Cross-dataset SAR--text retrieval results on SARLO-80.
We report Recall@1, Recall@5, and Recall@10 for both text-to-image (T$\rightarrow$I)
and image-to-text (I$\rightarrow$T) retrieval.}
\label{tab:retrieval_results}
\footnotesize
\setlength{\tabcolsep}{5pt}
\renewcommand{\arraystretch}{1.05}
\begin{tabular}{l ccc ccc}
\toprule
& \multicolumn{6}{c}{SARLO-80} \\
\cmidrule(lr){2-7}

& \multicolumn{3}{c}{T$\rightarrow$I}
& \multicolumn{3}{c}{I$\rightarrow$T} \\
\cmidrule(lr){2-4}
\cmidrule(lr){5-7}

Method
& R@1 & R@5 & R@10
& R@1 & R@5 & R@10 \\
\midrule
OpenCLIP~\cite{openclip}
& 0.05 & 0.37 & 0.71
& 0.05 & 0.27 & 0.48 \\

RemoteCLIP~\cite{liu2024remoteclip}
& 0.14 & 0.96 & 2.17
& 0.32 & 1.50 & 2.99 \\

 GeoRSCLIP~\cite{RS5M}
& 0.73 & 2.87 & 4.76
& 0.69 & 2.14 & 3.48 \\

SARCLIP~\cite{SARCLIP2025}
& 0.27 & 1.35 & 2.67
& 0.15 & 1.25 & 2.13 \\

SARVLM~\cite{ma2025sarvlm}
& 0.25 & 1.20 & 2.30
& 0.07 & 1.03 & 2.31 \\

\midrule
\multicolumn{7}{l}{\textit{Pretrained on ATRNet-SOS}} \\

CLIP (base)
& \underline{1.42}
& \underline{5.81}
& \underline{9.31}
& \underline{2.43}
& \textbf{7.72}
& \underline{12.10} \\

\textbf{ATRCLIP (ours)}
& \textbf{2.00}
& \textbf{7.56}
& \textbf{12.42}
& \textbf{2.57}
& \underline{7.54}
& \textbf{12.13} \\

\bottomrule
\end{tabular}
\end{table}

\subsection{Scene-Level Representation Learning}
\label{sec:scene_level}

We further evaluate scene-level representations on PIE-RGB-SAR~\cite{pie} by freezing
the visual backbone and training only the classification head. Table~\ref{tab:pie_scene_classification} shows that CLIP pretrained on ATRNet-SOS outperforms existing methods, demonstrating the effectiveness of our dataset in learning transferable global scene representations.

ATRCLIP achieves the best performance on the benchmark, improving mAP over SARCLIP by 4.34 percentage points on PIE-RGB-SAR. It also outperforms CLIP  pretrained on ATRNet-SOS. Together with the object-level results, these gains show that optical-assisted training improves both target-level and scene-level representations.

\subsection{Cross Dataset Image--Text Retrieval}
\label{sec:retrieval}

To evaluate the generalization of SAR language alignment, we conduct image--text retrieval experiments on SAR2Opt~\cite{sar2opt} subset of STCC~\cite{STCC} and a subset of SARLO-80~\cite{2026sarlo80}. Both benchmarks originate from data
sources distinct from ATRNet-SOS.

As shown in Tables~\ref{tab:retrieval_results_stcc}
and~\ref{tab:retrieval_results}, CLIP pretrained
on ATRNet-SOS consistently outperforms the competing SAR--language models. For text-to-image retrieval, it achieves an R@10 of 9.31 on SARLO-80, compared with  4.76 for  GeoRSCLIP, and 6.11 on STCC-SAR2Opt, compared with 3.42 for SARVLM. These results demonstrate that the representations learned from ATRNet-SOS generalize effectively to unseen datasets. Using the same pretraining data, ATRCLIP further raises R@10 by 3.11 points to 12.42, demonstrating the additional benefit of optical privileged supervision for cross-modal alignment.

Despite these relative gains, the absolute recall remains low across all methods, highlighting substantial domain gaps among heterogeneous SAR data sources. These gaps may stem from differences in sensor characteristics, image quality, and annotation granularity. The consistent advantage of ATRNet-SOS pretraining suggests that temporally close pairs and multi-level descriptions provide more reliable multimodal supervision and help mitigate, but do not eliminate, these domain shifts. Robust cross-dataset SAR--language retrieval therefore remains an open challenge.

\begin{table}[t]
\centering
\caption{Ablation study of MGOA and TPC on ATRNet-SOS retrieval.
The \textbf{best} results are highlighted in bold.}
\label{tab:ablation_retrieval}
\resizebox{\columnwidth}{!}{
\begin{tabular}{cc ccc ccc}
\toprule
\multirow{2}{*}{MGOA} &
\multirow{2}{*}{TPC} &
\multicolumn{3}{c}{T$\rightarrow$I} &
\multicolumn{3}{c}{I$\rightarrow$T} \\
\cmidrule(lr){3-5}
\cmidrule(lr){6-8}
& &
R@1$\uparrow$ & R@5$\uparrow$ & R@10$\uparrow$ &
R@1$\uparrow$ & R@5$\uparrow$ & R@10$\uparrow$ \\
\midrule
            &             & 24.58 & 49.90 & 61.85 & 24.02 & 49.82 & 61.23 \\
            & \checkmark  & 25.20 & 51.29 & 63.23 & 24.97 & 51.09 & 63.09 \\
\checkmark  &             & 24.97 & 51.07 & 63.12 & 24.82 & 51.38 & 63.07 \\
\checkmark  & \checkmark  &
\textbf{25.46} & \textbf{52.69} & \textbf{64.06} &
\textbf{26.04} & \textbf{52.67} & \textbf{63.82} \\
\bottomrule
\end{tabular}}
\end{table}

\begin{table}[t]
\centering
\caption{Ablation study of MGOA and TPC on SSDD after 12-epoch fine-tuning.
}
\label{tab:ablation_ssdd}
\footnotesize
\begin{tabular}{cc ccc}
\toprule
MGOA & TPC &
mAP$\uparrow$ &
AP$_{50}\uparrow$ &
AP$_{75}\uparrow$ \\
\midrule
            &             & 48.69 & 84.54 & 51.52 \\
\checkmark  &             & 50.14 & 86.25 & 54.69 \\
            & \checkmark  & 48.84 & 83.86 & 52.75 \\
\checkmark  & \checkmark  &
\textbf{50.30} &
\textbf{86.35} &
\textbf{55.92} \\
\bottomrule
\end{tabular}
\end{table}

\subsection{Ablation Studies and Visualization}
\label{sec:ablation}

We ablate MGOA and TPC on image-text retrieval and object
detection to evaluate cross-modal alignment and object-level
representations, respectively. As shown in
Table~\ref{tab:ablation_retrieval}, either module improves
bidirectional retrieval, while their combination performs best
across all six Recall metrics. MGOA provides scene- and instance-level
optical guidance, whereas TPC aligns direct and optical-mediated
SAR--text predictions, explaining their complementary gains.

\begin{figure}[!t]
\centering
\includegraphics[width=0.5\textwidth]{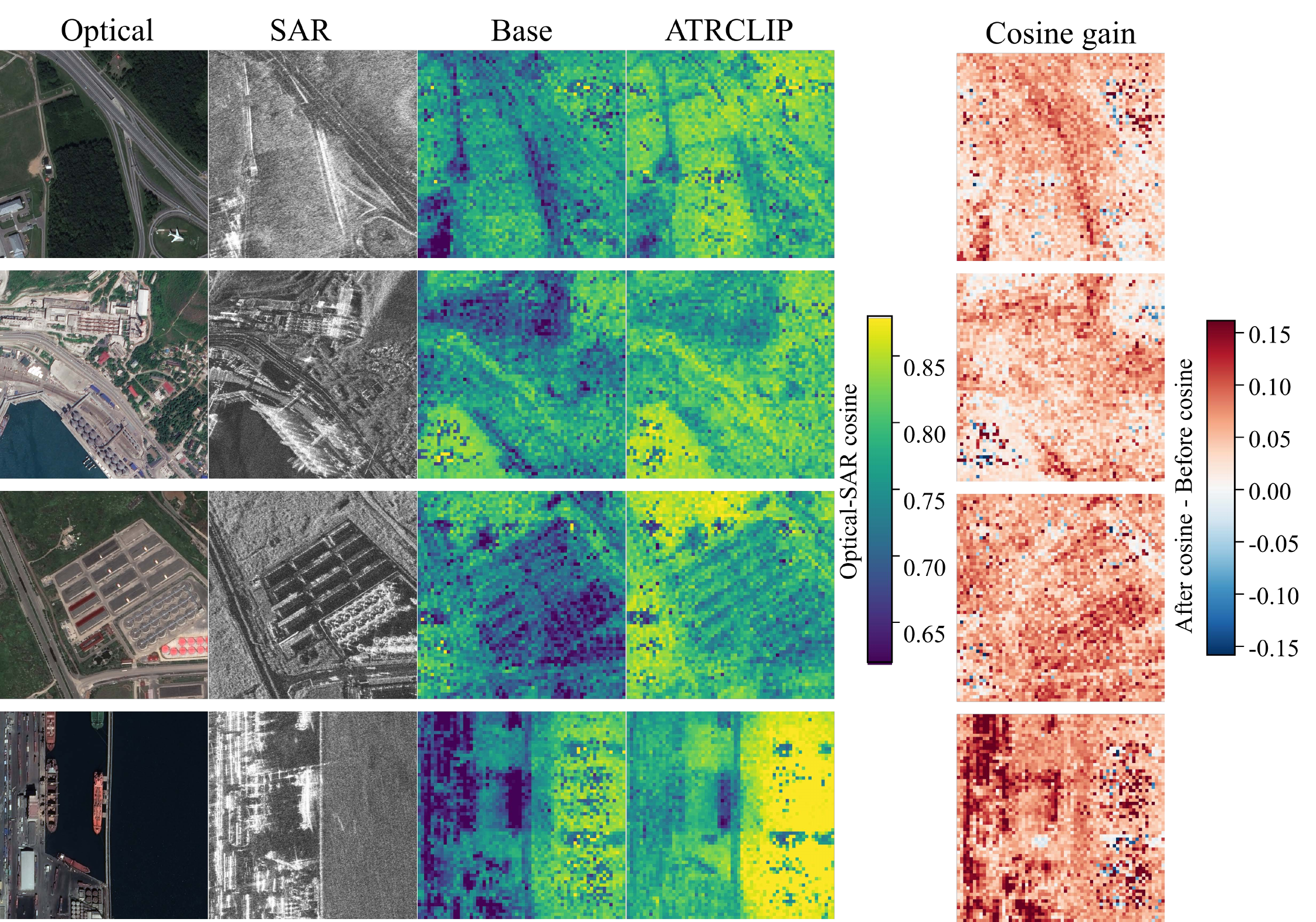}
\caption{ATRCLIP introduces optical features as supervision during training, producing SAR representations with consistently higher similarity to their optical counterparts. }
\label{fig:可视化}
\end{figure}

The detection results in
Table~\ref{tab:ablation_ssdd} further reveal the different effects of the two modules on target level representation learning. MGOA alone improves mAP and $\mathrm{AP}_{75}$ by 1.45 and 3.17 points over the baseline, showing a stronger impact on precise localization. TPC provides a smaller gain in overall mAP. When combined, the two modules achieve the best detection performance. Together with the retrieval ablation, these results support the complementary roles of MGOA in strengthening SAR visual representations and TPC in improving SAR-Text semantic consistency.
In addition, we visualize the effect of optical knowledge transfer in Fig.~\ref{fig:可视化}. The feature distributions indicate that ATRCLIP brings SAR representations into closer alignment with optical counterparts, thereby improving both visual feature quality and correspondence with textual semantics.

\section{Conclusion}

We show that multimodal SAR learning benefits from temporally reliable optical supervision and instance-grounded language annotations. ATRNet-SOS provides near-synchronous optical--SAR pairs, verified instance correspondence, and multilevel SAR descriptions, while ATRCLIP transfers optical structural and semantic knowledge into SAR representations. Improvements across target, scene, and cross-dataset retrieval validate their effectiveness and transferability. ATRNet-SOS further provides a foundation for multimodal SAR tasks such as registration, generation, detection, fusion, and visual question answering.

\section*{LLM Usage Statement}

DeepSeek was used to assist with English-language editing and revision of selected passages, with LaTeX formatting, with the preparation of selected vector figure elements, and with the writing of selected code. All AI-assisted outputs were reviewed and revised by the authors, who take full responsibility for the scientific content and the final manuscript.

\clearpage
\maketitlesupplementary

\setcounter{section}{0}
\setcounter{subsection}{0}
\setcounter{subsubsection}{0}
\renewcommand{\thesection}{S\arabic{section}}
\renewcommand{\thesubsection}{\thesection.\arabic{subsection}}

\section{Overview}
\label{sec:rationale}

This supplementary material provides additional details on the construction and annotation of ATRNet-SOS, the implementation and evaluation of ATRCLIP, and exploratory experiments on broader multimodal applications. The contents are organized as follows:
\begin{itemize}
\item ~\ref{Dataset Construction and Annotation}. Dataset Construction and Annotation. Describes the optical–SAR registration pipeline, image tiling and quality filtering procedures, and provides additional visualizations of annotated aircraft and ship instances.
\item ~\ref{sec:pretraining_config}. Implementation Details and Additional Experiments. Presents the training configurations, implementation details of ATRCLIP and supplementary experimental results and analyses.
\item ~\ref{exploratory}. Exploratory Multimodal Applications. Explores the applicability of ATRNet-SOS to various multimodal tasks, including object detection, optical–SAR image registration, and cross modal image generation, through quantitative evaluations and qualitative visualizations.
\end{itemize}

\section{Dataset Construction and Annotation}
\label{Dataset Construction and Annotation}
\subsection{Optical--SAR Image Registration}

The quality and reliability of ATRNet-SOS critically depend on accurate spatial registration between optical and SAR imagery. During data registration, we adopt a semi-automatic strategy combining automated registration with manual refinement. First, optical and SAR images are projected into a common geographic coordinate system using Rational Polynomial Coefficient (RPC) parameters, and their valid overlapping regions are extracted. We then employ a block-wise Harris detector to extract spatially distributed, stable keypoints from optical images. Cross modal correspondences are established through epipolar-constrained template matching, followed by iterative refinement of the SAR RPC and affine correction parameters based on matching residuals. For image pairs with substantial registration discrepancies, experts manually identify additional correspondences at structurally distinctive locations, such as road intersections, road corners, and prominent scattering features. At least 50 tie points are used for each full-scene image pair to support reliable cross modal registration and spatial correspondence.
\subsection{Image Tiling and Annotation}
To construct the ATRNet-SOS subset, the original full-scene optical–SAR image pairs are cropped into spatially corresponding patches of 1024 × 1024 pixels, with an overlap of 100 pixels between adjacent patches. For objects intersecting patch boundaries, truncated bounding boxes are retained if their remaining area is at least 25\% of the original bounding box area, balancing sample diversity and annotation reliability. Subsequently, an automated filtering procedure removes all-zero patches, invalid imaging regions, and homogeneous open-sea patches with extremely limited texture information, reducing the influence of uninformative samples during model training.

All objects are annotated with oriented bounding boxes (OBBs) following the DOTA format. Given the acquisition interval of within 24 h, objects identified as the same physical instance at corresponding geographic locations are considered aligned across modalities. To account for potential instance discrepancies, particularly for dynamic targets, we replace the original difficulty flag in the DOTA format~\cite{DOTA} with a binary correspondence indicator, where “1” denotes an aligned instance and “0” denotes a non-aligned instance. For storage tanks, variations in imaging geometry and target height can cause spatial discrepancies between SAR scattering responses and their corresponding optical structures. We therefore annotate the prominent scattering regions directly in SAR imagery rather than transferring optical bounding boxes, ensuring that the annotations accurately reflect modality-specific target characteristics.

\begin{figure*}[t]
\centering
\includegraphics[width=0.8\textwidth]{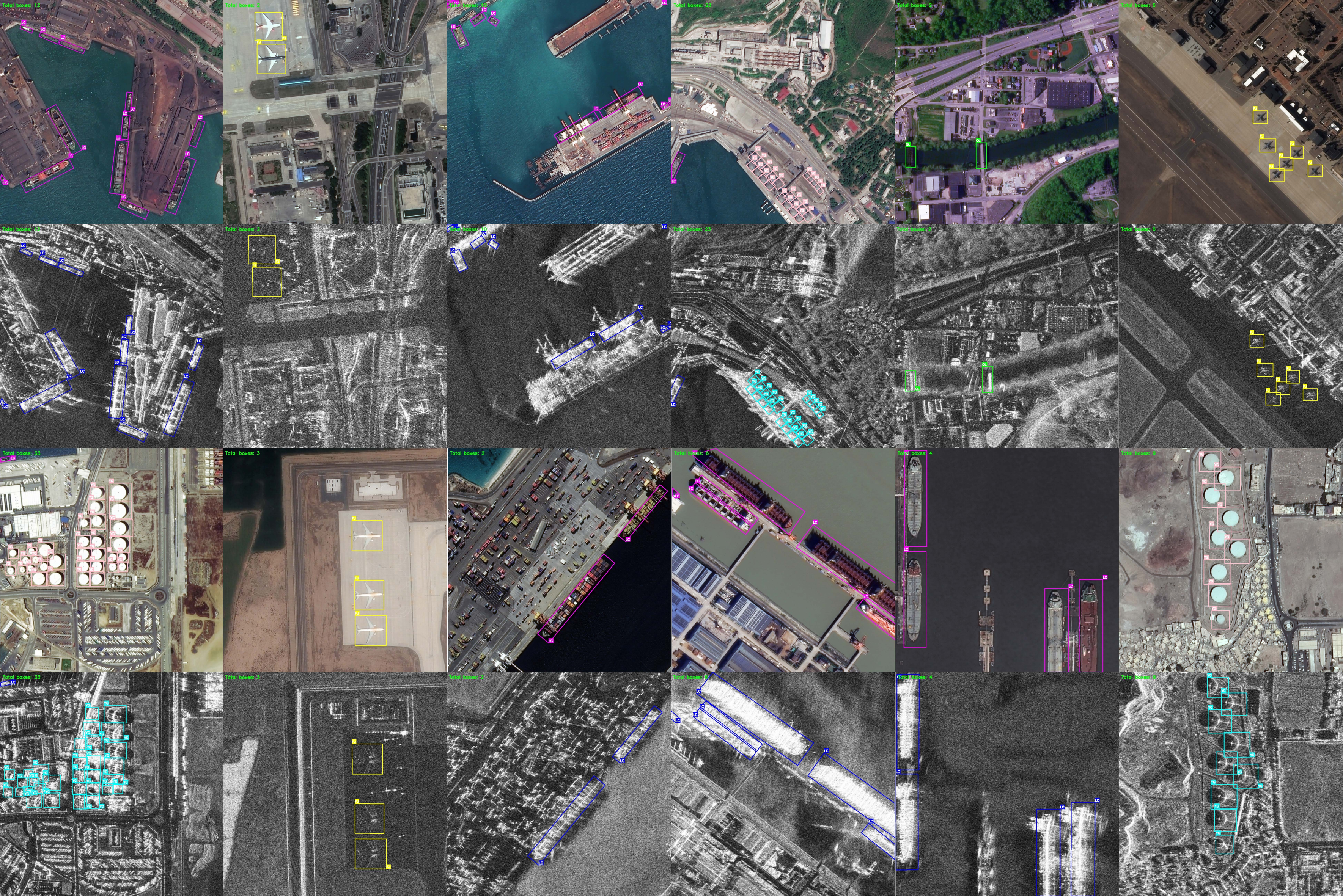}
\caption{Visualization of Aligned Object Annotations }
\label{fig:对齐目标}
\end{figure*}

\section{Implementation Details and Additional Experiments}
\label{sec:pretraining_config}
\subsection{Pre-training Configurations}
\noindent\textbf{Overall Configuration.}
ATRCLIP adopts a two-stage pre-training strategy with ViT-B/16 as the visual backbone in both stages. Training is conducted on the ATRNet-SOS subset, comprising 116,734 optical–SAR image pairs for pre-training and 6,144 pairs for validation. Both stages employ the AdamW optimizer with a cosine learning rate schedule. Detailed configurations are provided in Tab.~\ref{tab:pretraining_config}.

\textbf{Stage 1: Optical--Text Pre-training.}
The optical and text encoders are initialized from 
standard OpenCLIP weights and optimized using 
symmetric contrastive learning to establish a reliable 
optical--text semantic space.
To ensure supervision reliability, image pairs containing 
changed targets are excluded. For each epoch, one caption is randomly sampled per image.
The best checkpoint is selected based on the mean recall 
of bidirectional image--text retrieval on the validation set.

\textbf{Stage 2: Tri-modal Joint Pre-training.}
The second stage uses optical--SAR image pairs 
with associated textual descriptions.
The optical and text encoders inherit the weights from 
Stage 1, while the SAR encoder is independently 
initialized from standard OpenCLIP visual weights.
Training employs separate scene and instance data streams, 
with verified instance pairs providing 
instance level supervision.
For image pairs containing changed targets, 
optical guidance is disabled while SAR--text supervision 
is retained to avoid unreliable cross modal constraints.
Modality specific learning rates are applied to the three encoders, 
which are jointly optimized through global contrastive learning, 
optical assistance, TPC, and instance level supervision.
The final model retains only the SAR and text encoders 
for downstream inference.

\begin{table}[t]
    \centering
    \caption{Detailed configurations of two-stage pre-training.}
    \label{tab:pretraining_config}
    \resizebox{\columnwidth}{!}{
    \begin{tabular}{lcc}
        \toprule
        \textbf{Configuration} &
        \textbf{Stage 1} &
        \textbf{Stage 2} \\
        \midrule
        Backbone & ViT-B/16 & ViT-B/16 \\
        Input Size & $224\times224$ & $224\times224$ \\
        Training Epochs & 18 & 18 \\
        Optimizer & AdamW & AdamW \\
        Base Learning Rate & $4\times10^{-5}$ & $4\times10^{-5}$ \\
        LR Scheduler & Cosine & Cosine \\
        Warmup & 200 steps & 200 steps \\
        Weight Decay & 0.05 & 0.05 \\
        AdamW $\beta$ & (0.9, 0.98) & (0.9, 0.98) \\
        Global Batch Size & 32 & 32 \\
        GPUs & 4 & 2 \\
        Optical LR Multiplier & 1.0 & 0.15 \\
        Text LR Multiplier & 1.0 & 0.10 \\
        Instance Batch Size & -- & 32 \\
        Instance Context Scale & -- & $\mathcal{U}(1.1,1.5)$ \\
        Precision & AMP & AMP \\
        \bottomrule
    \end{tabular}
    }
\end{table}

\subsection{Additional Experimental Analysis}
\label{additional experimental analysis}
Due to the space limitations of the main paper, we provide additional experiments and analyses in the supplementary material. To further evaluate scene level understanding, we conduct additional experiments on the WHU-OPT-SAR dataset. We also perform zero-shot and few-shot classification to assess cross modal semantic generalization and the transferability of learned SAR representations under limited supervision, respectively.
\subsubsection{Additional Scene Classification Results}
To further evaluate scene level representation learning, we conduct additional experiments on WHU-OPT-SAR following the same frozen backbone protocol as PIE-RGB-SAR in the main paper. As shown in Tab.~\ref{tab:optsar_scene_classification}, CLIP pretrained on ATRNet-SOS outperforms existing methods across all metrics, achieving a 1.30 point improvement in mAP over the strongest competing model. ATRCLIP further improves mAP to 91.31 and F1 to 80.47, consistently achieving the best performance. These results corroborate the findings on PIE-RGB-SAR, further demonstrating the effectiveness of ATRNet-SOS pretraining and the contribution of optical assistance to transferable scene level SAR representations.
\begin{table}[t]
\centering
\caption{Scene classification results on WHU-OPT-SAR with frozen backbones and 6-epoch downstream training.}
\label{tab:optsar_scene_classification}
\footnotesize
\setlength{\tabcolsep}{5pt}
\renewcommand{\arraystretch}{1.05}
\begin{tabular}{l c cccc}
\toprule
Method & Backbone
& P$\uparrow$ & R$\uparrow$ & F1$\uparrow$ & mAP$\uparrow$ \\
\midrule
OpenCLIP~\cite{openclip}
& ViT-B/16
& 84.94 & 68.95 & 76.11 & 87.84 \\

RemoteCLIP~\cite{liu2024remoteclip}
& ViT-B/32
& 86.14 & 63.36 & 73.01 & 85.90 \\

SARCLIP~\cite{SARCLIP2025}
& ViT-B/16
& 85.49 & 71.24 & 77.72 & 89.28 \\

RS5M~\cite{RS5M}
& ViT-B/32
& 84.92 & 62.09 & 71.73 & 84.77 \\

SARVLM~\cite{ma2025sarvlm}
& ViT-B/32
& 84.90 & 70.44 & 77.00 & 88.43 \\

\midrule
\multicolumn{6}{l}{\textit{Pretrained on ATRNet-SOS}} \\
CLIP (base)
& ViT-B/16
& \underline{87.31}
& \underline{72.72}
& \underline{79.35}
& \underline{90.58} \\

\textbf{ATRCLIP (ours)}
& ViT-B/16
& \textbf{88.07}
& \textbf{74.07}
& \textbf{80.47}
& \textbf{91.31} \\

\bottomrule
\end{tabular}
\vspace{-2mm}
\end{table}

\subsubsection{Zero-Shot and Few-Shot Classification}
\textbf{Zero-shot and Few-shot Classification Dataset.} To evaluate cross-modal semantic generalization and the transferability of SAR representations under limited supervision, we construct a target-level SAR classification subset from the test images of M4-SAR~\cite{m4sar}. The subset covers five categories: bridge, harbor, storage tank, playground, and airport. We randomly select 1,000 target crops per category, yielding 5,000 SAR images of size 224 × 224 pixels. M4-SAR is independent of the pretraining datasets used by the evaluated models, providing a common benchmark for assessing zero-shot semantic generalization and few-shot representation transferability.

\textbf{Zero-shot Classification.} We evaluate zero-shot classification on the M4-SAR subset to assess cross-modal semantic generalization. As shown in Tab.~\ref{tab:zero_shot_classification}, ATRCLIP achieves the best Top-1 accuracy (29.5\%), MRR (54.4\%), and Macro-F1 (26.0\%), outperforming the strongest competing methods by 2.1, 2.3, and 1.2 percentage points, respectively. Compared with CLIP (base) pretrained on the ATRNet-SOS dataset, ATRCLIP improves Top-1 accuracy and Macro-F1 by 6.1 and 9.5 points. These improvements suggest that optical assistance facilitates more effective alignment between SAR representations and category semantics beyond conventional SAR–Text contrastive learning. Despite the modest absolute classification accuracy, consistent gains across classification and ranking metrics further demonstrate the potential of ATRCLIP for zero-shot semantic generalization.

\begin{figure*}[t]
\centering
\includegraphics[width=0.8\textwidth]{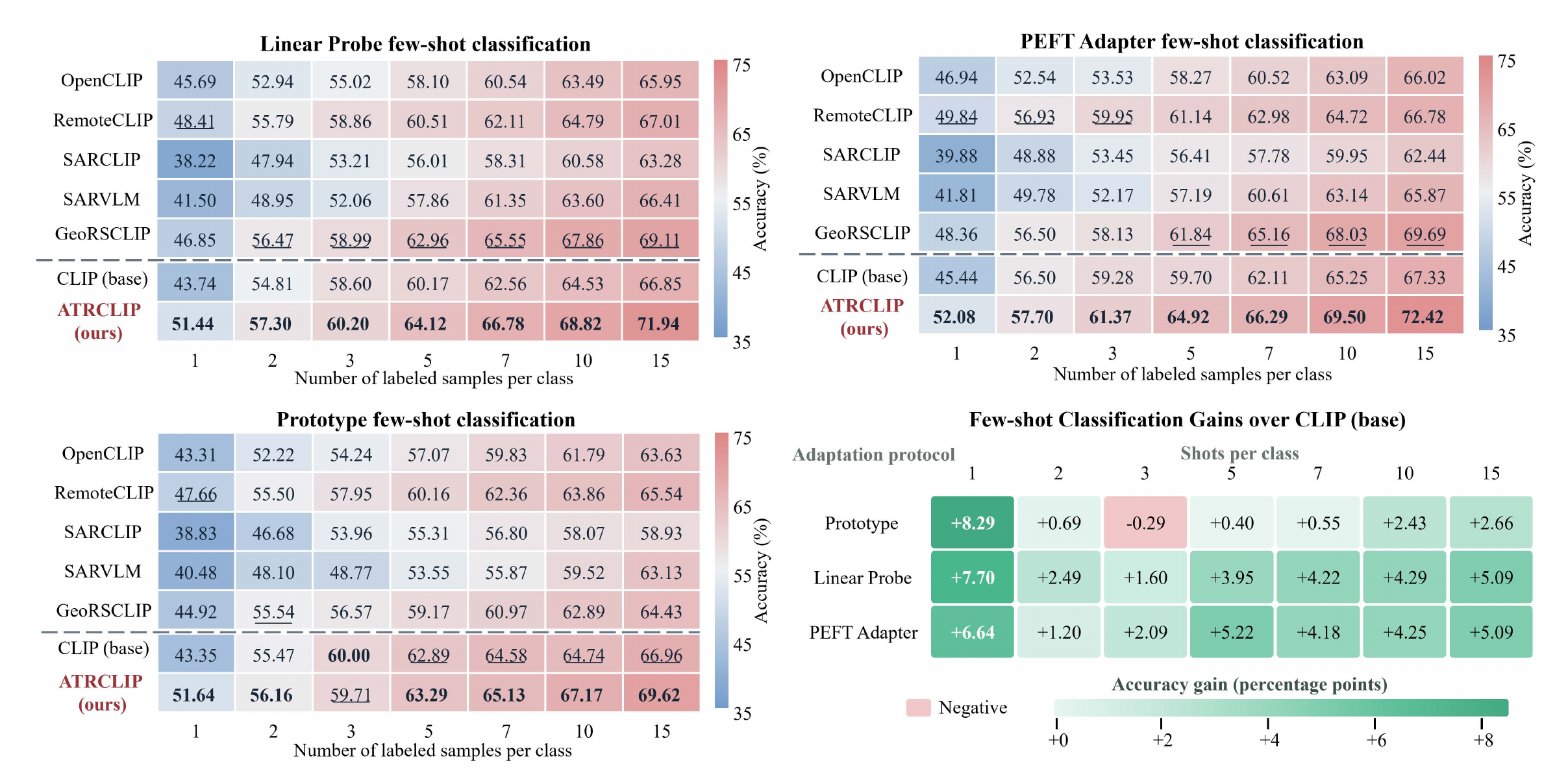}
\caption{\textbf{Few-shot classification results on M4-SAR.} The top left, top right, and bottom left panels show results under Linear Probe, PEFT Adapter, and Prototype protocols, respectively. The bottom right panel presents ATRCLIP's accuracy gains over CLIP (base). }
\label{fig:少样本实验}
\end{figure*}

\begin{table}[t]
\centering
\caption{Zero-shot classification results on the M4-SAR subset.
The best and second-best results are highlighted in bold
and underlined, respectively.}
\label{tab:zero_shot_classification}
\footnotesize
\setlength{\tabcolsep}{4pt}
\renewcommand{\arraystretch}{1.05}
\begin{tabular}{lcccc}
\toprule
Method 
& Top-1$\uparrow$ 
& Top-2$\uparrow$ 
& MRR$\uparrow$ 
& Macro-F1$\uparrow$ \\
\midrule

OpenCLIP~\cite{openclip}
& 21.2 & 38.6 & 46.7 & 20.1 \\

RemoteCLIP~\cite{liu2024remoteclip}
& 24.4 & \textbf{53.9} & 51.9 & 17.2 \\

SARCLIP~\cite{SARCLIP2025}
& 26.1 & 41.9 & 48.5 & 16.0 \\

GeoRSCLIP~\cite{RS5M}
& 26.4 & 48.1 & \underline{52.1} & 17.3 \\

SARVLM~\cite{ma2025sarvlm}
& \underline{27.4} & 43.1 & 49.6 & \underline{24.8} \\

\midrule
\multicolumn{5}{l}{\textit{Pretrained on ATRNet-SOS}} \\

CLIP (base)
& 23.4 & 45.8 & 48.3 & 16.5 \\

\textbf{ATRCLIP (ours)}
& \textbf{29.5} 
& \underline{52.8} 
& \textbf{54.4} 
& \textbf{26.0} \\

\bottomrule
\end{tabular}
\vspace{-2mm}
\end{table}

\textbf{Few-Shot Classification.}  To further evaluate the discriminability and transferability of SAR representations under limited supervision, we conduct few-shot classification experiments on M4-SAR using three evaluation protocols: Prototype, Linear Probe, and PEFT Adapter, with 1, 2, 3, 5, 7, 10, and 15 labeled samples per class. These protocols assess different aspects of pretrained representations. Prototype constructs class prototypes by averaging features from labeled samples and performs similarity-based classification without additional training, directly evaluating the discriminability of the original feature space. Linear Probe trains only a linear classifier on frozen visual features to assess their linear separability. PEFT Adapter introduces a small number of trainable parameters while keeping the pretrained backbone frozen, evaluating the adaptability of learned representations under limited supervision. 

\begin{table*}[t]
\centering
\caption{Comparison of multimodal oriented object detection
performance, model complexity, and inference efficiency
on the detection subset of ATRNet-SOS.
The best and second-best results are highlighted in bold
and underlined, respectively.}
\label{tab:multimodal_detection}
\footnotesize
\setlength{\tabcolsep}{6pt}
\renewcommand{\arraystretch}{1.1}
\begin{tabular}{lcccccccc}
\toprule
Method
& Params. (M)$\downarrow$
& FLOPs (G)$\downarrow$
& Time (ms)$\downarrow$
& P$\uparrow$
& R$\uparrow$
& mAP$_{50}\uparrow$
& mAP$_{50:95}\uparrow$
& mAP$_{75}\uparrow$ \\
\midrule

CFT~\cite{CFT}
& 53.8 & 31.8 & 40.6
& 0.7362 & 0.6833 & 0.7208 & 0.4792 & 0.5504 \\

CALNet~\cite{CALNet}
& 48.2 & 53.4 & 29.1
& 0.7536 & \underline{0.6899}
& \underline{0.7358} & 0.4826 & 0.5492 \\

CMADet~\cite{CMADet}
& 41.5 & 31.8 & 46.7
& 0.7301 & 0.6460 & 0.7014 & 0.4381 & 0.4791 \\

CSSA~\cite{CSSA}
& \textbf{13.5} & \textbf{21.4} & \textbf{12.3}
& 0.7444 & \textbf{0.6940}
& \textbf{0.7375} & 0.4754 & 0.5369 \\

E2E-OSDet~\cite{m4sar}
& \underline{24.7} & 40.7 & \underline{20.9}
& \textbf{0.7688} & 0.6699 & 0.7323
& \textbf{0.4867} & \textbf{0.5570} \\

ICAFusion~\cite{icafusion}
& 29.0 & \underline{26.7} & 23.6
& \underline{0.7609} & 0.6801 & 0.7320
& \underline{0.4843} & \underline{0.5533} \\

MMIDet~\cite{mmidet}
& 53.8 & 31.8 & 41.9
& 0.7364 & 0.6665 & 0.7222 & 0.4677 & 0.5307 \\

\bottomrule
\end{tabular}
\vspace{-2mm}
\end{table*}

\begin{table*}[t]
\centering
\caption{Comparison of optical--SAR image matching performance
on the registration subset of ATRNet-SOS.
Alignment deviations are measured relative to the existing
spatial correspondence. The best and second-best results
are highlighted in bold and underlined.}
\label{tab:multimodal_registration}
\footnotesize
\setlength{\tabcolsep}{5pt}
\renewcommand{\arraystretch}{1.1}

\begin{tabular}{lcccccc}
\toprule
Method
& Failure Rate$\downarrow$
& Mean Dev. (px)$\downarrow$
& Median Dev. (px)$\downarrow$
& Within 5 px$\uparrow$
& Within 10 px$\uparrow$
& Time (s)$\downarrow$ \\
\midrule

MINIMA-RoMa~\cite{minima,roma}
& \textbf{0.000}
& \underline{18.18}
& \underline{17.25}
& \textbf{0.4808}
& \textbf{0.6809}
& 0.473 \\

RoMa~\cite{roma}
& \textbf{0.000}
& 184.22
& 181.59
& \underline{0.2962}
& \underline{0.4420}
& 1.083 \\

LoFTR~\cite{loftr}
& \textbf{0.000}
& 191.61
& 181.19
& 0.0679
& 0.1106
& 0.109 \\

MatchAnything-EloFTR~\cite{matchanything}
& 0.043
& 263.88
& 242.40
& 0.2485
& 0.3716
& 0.110 \\

XoFTR~\cite{xoftr}
& \underline{0.012}
& 608.78
& 575.54
& 0.0832
& 0.1409
& \underline{0.090} \\

SuperPoint-LightGlue~\cite{Lindenberger_2023_ICCV}
& 0.194
& 912.57
& 829.01
& 0.0908
& 0.1660
& \textbf{0.031} \\

MatchAnything-RoMa~\cite{matchanything,roma}
& \textbf{0.000}
& \textbf{15.48}
& \textbf{14.62}
& 0.4181
& 0.6405
& 0.313 \\

\bottomrule
\end{tabular}
\vspace{-2mm}
\end{table*}
 \begin{table}[t]
    \centering
    \caption{SAR-to-optical image generation results
    on the paired subset of ATRNet-SOS.
    The best and second-best results are highlighted
    in bold and underlined, respectively.}
    \label{tab:cross_modal_generation}
    \footnotesize
    \setlength{\tabcolsep}{5pt}
    \renewcommand{\arraystretch}{1.1}
    \begin{tabular}{lcccc}
        \toprule
        Method
        & PSNR (dB)$\uparrow$
        & SSIM$\uparrow$
        & L1$\downarrow$
        & L2$\downarrow$ \\
        \midrule
        pix2pixHD~\cite{pix2pix}
        & \textbf{14.9513}
        & \textbf{0.3630}
        & \textbf{0.1421}
        & \textbf{0.0346} \\

        BBDM~\cite{bbdm}
        & \underline{14.0828}
        & \underline{0.3507}
        & \underline{0.1613}
        & \underline{0.0423} \\

        DDBM~\cite{ddbm}
        & 12.4938
        & 0.3001
        & 0.1996
        & 0.0591 \\
        \bottomrule
    \end{tabular}
    \vspace{-2mm}
\end{table}
ATRCLIP consistently achieves strong performance across all three protocols, with particularly notable gains in low-shot settings. Compared with CLIP (base), ATRCLIP improves 1-shot accuracy by 8.29, 7.70, and 6.64 percentage points under Prototype, Linear Probe, and PEFT Adapter, respectively, and achieves the best results across all Linear Probe and PEFT Adapter settings. These findings demonstrate that multigranularity optical assistance improves the discriminability and transferability of SAR representations, consistent with the object and scene level evaluations in the main paper.

Notably, several optical remote sensing vision–language models outperform SAR-specific models in few-shot classification. We hypothesize that this may arise from the sensitivity of SAR scattering patterns to spatial resolution and imaging conditions, whose variations can alter scattering characteristics and hinder the learning of consistent and discriminative representations, particularly under limited supervision. In contrast, ATRNet-SOS provides optical–SAR pairs with a controlled range of sub-meter resolutions and verified instance correspondences. Building upon this foundation, ATRCLIP leverages multigranularity optical supervision to enhance the discriminability and transferability of SAR representations.

\section{Exploratory Multimodal Applications}
\label{exploratory}
\begin{figure*}[t]
\centering
\includegraphics[width=0.8\textwidth]{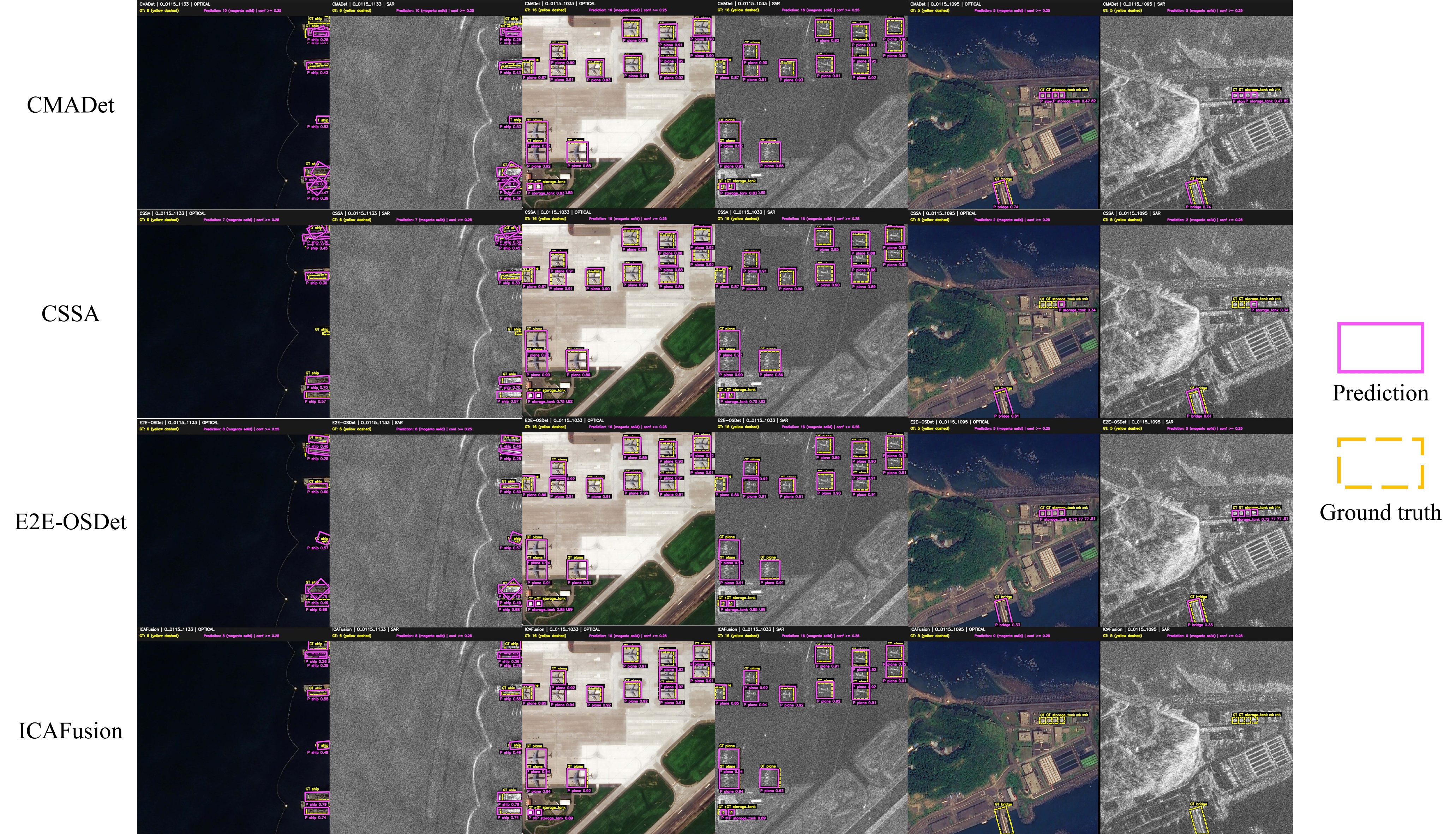}
\caption{Qualitative comparison of representative multimodal
object detection methods on ATRNet-SOS}
\label{fig:多模态目标检测}
\end{figure*}

\begin{figure*}[!t]
\centering
\includegraphics[width=0.8\textwidth]{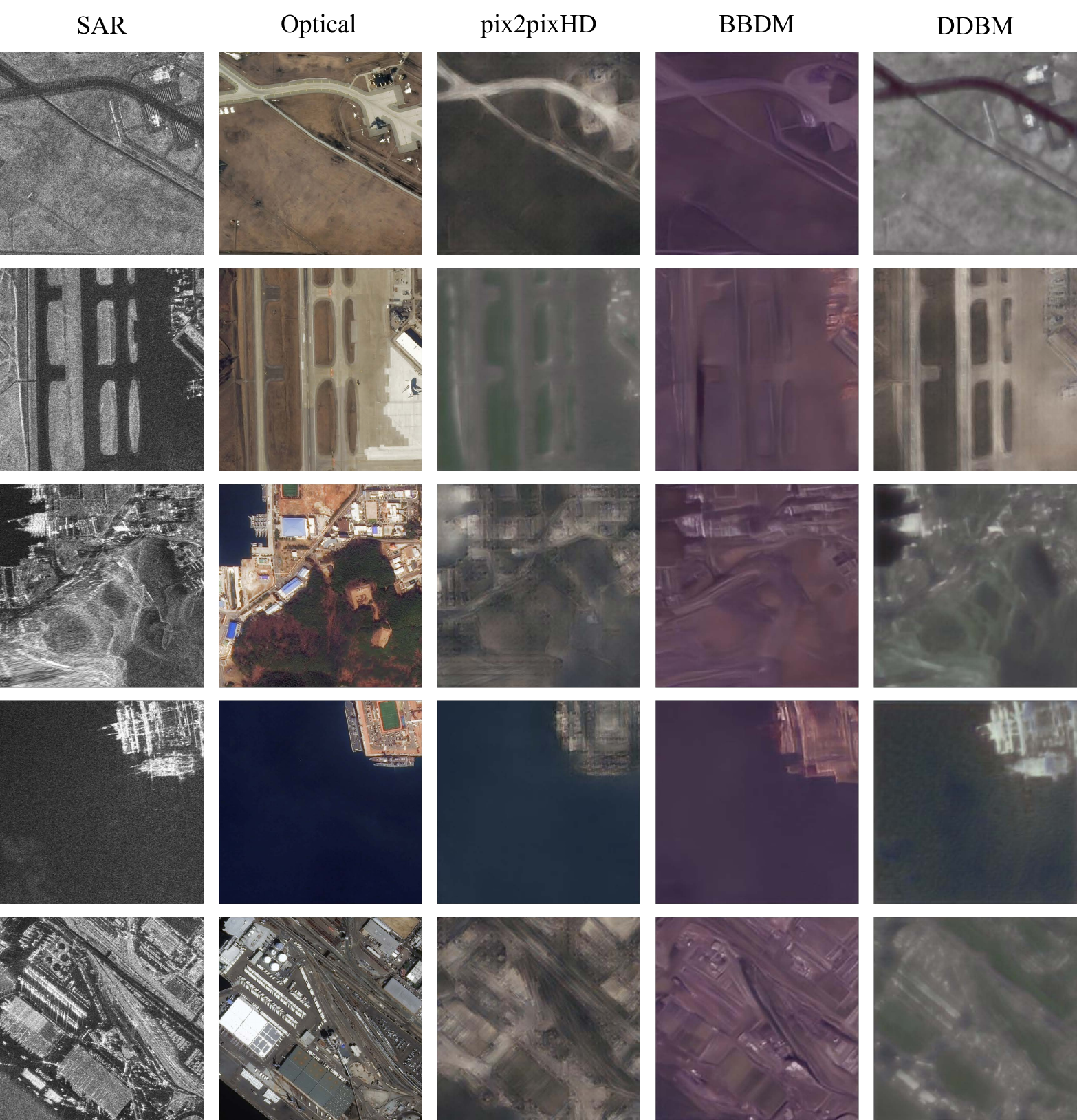}
\caption{Visualization of Cross-modal Image Generation Results on ATRNet-SOS }
\label{fig:跨膜态生成}
\end{figure*}

\textbf{Exploratory Multimodal Object Detection. }To investigate the potential of ATRNet-SOS for multimodal object detection, we construct a detection subset with derived from ATRNet-SOS, containing 7,592 training and 1,000 test optical–SAR pairs with oriented annotations for aircraft, ships, storage tanks, and bridges. We evaluate seven representative multimodal detectors, including CFT~\cite{CFT}, CALNet~\cite{CALNet}, CMADet~\cite{CMADet}, CSSA~\cite{CSSA}, E2E-OSDet~\cite{m4sar}, ICAFusion~\cite{icafusion}, and MMIDet~\cite{mmidet}. All models are trained from scratch for 100 epochs with an input resolution of 512 × 512 under comparable optimization settings. 

The results shown in Tab.~\ref{tab:multimodal_detection} demonstrate that ATRNet-SOS supports diverse multimodal detection architectures, with E2E-OSDet achieving the highest mAP@50:95 (48.67\%) and CSSA offering the best efficiency with 13.5M parameters and 12.3 ms inference time. These exploratory results highlight the potential of ATRNet-SOS for multimodal object detection. By minimizing the temporal gap between optical and SAR acquisitions, ATRNet-SOS enables reliable cross-modal instance correspondence for dynamic targets such as aircraft and ships. Combined with oriented bounding box annotations, these aligned observations provide a valuable testbed for investigating multimodal feature fusion and object localization in dynamic airport and maritime environments.

\textbf{Exploratory Cross-modal Image Registration.} To investigate the applicability of ATRNet-SOS to optical–SAR image registration, we construct a registration subset derived from ATRNet-SOS, comprising 1,000 aligned optical–SAR image pairs. Adapting the evaluation framework of Corley et al.~\cite{Corley}, we evaluate seven representative feature matching methods: MINIMA-RoMa~\cite{minima,roma}, RoMa~\cite{roma}, LoFTR~\cite{loftr}, MatchAnything-EloFTR~\cite{matchanything}, XoFTR~\cite{xoftr}, SuperPoint-LightGlue~\cite{Lindenberger_2023_ICCV}, and MatchAnything-RoMa~\cite{matchanything,roma}. Each method establishes cross-modal feature correspondences, followed by affine transformation estimation using RANSAC. To evaluate consistency with the existing registration, we use corresponding pixel coordinates in the aligned optical–SAR pairs as reference correspondences. A regular \(20\times20\) grid of control points is used to measure deviations between transformed and reference coordinates, rather than errors against independently annotated ground truth. We report the failure rate, mean and median alignment deviations, proportions of control points within 5 and 10 pixels, and average processing time.

As shown in Tab.~\ref{tab:multimodal_registration}, MINIMA-RoMa and MatchAnything-RoMa achieve the most competitive alignment performance, both with zero matching failures. MatchAnything-RoMa obtains the lowest mean and median deviations of 15.48 and 14.62 pixels, while MINIMA-RoMa achieves the highest proportions of control points within 5 and 10 pixels, reaching 48.08\% and 68.09\%, respectively. Other methods exhibit larger deviations, highlighting the challenges posed by substantial appearance differences between optical and SAR imagery. These results demonstrate the potential of ATRNet-SOS as a benchmark for evaluating cross-modal image matching methods and motivate further research on robust optical–SAR registration.

\textbf{Exploratory Cross-modal Image Generation.} To explore the potential of ATRNet-SOS for cross-modal image generation, we conduct SAR-to-optical image translation experiments on a paired subset derived from ATRNet-SOS, comprising 7,592 training and 1,000 test image pairs. We evaluate three representative generative models, pix2pixHD~\cite{pix2pix}, BBDM~\cite{bbdm}, and DDBM~\cite{ddbm}, using SAR images as inputs and their paired optical images as supervision targets. All experiments use an image resolution of 256 × 256 pixels. We assess reconstruction quality using peak signal-to-noise ratio (PSNR), structural similarity (SSIM), and L1 and L2 errors.

 As shown in Tab.~\ref{tab:cross_modal_generation}, pix2pixHD achieves the best results across all four metrics, with a PSNR of 14.95 dB and an SSIM of 0.363, followed by BBDM and DDBM. Nevertheless, the relatively low PSNR and SSIM values highlight the challenges of reconstructing optical appearance from SAR scattering information. This difficulty arises from the substantial differences in imaging mechanisms, as SAR observations do not uniquely determine optical colors and textures. These exploratory results demonstrate the applicability of ATRNet-SOS to cross-modal image generation and motivate further investigation into structural reconstruction and semantic consistency across modalities.

{\small
\bibliographystyle{ieeenat_fullname}
\bibliography{sup-ref}
}
\end{document}